\pdfoutput=1
\RequirePackage{fix-cm}
\documentclass[10pt,letterpaper]{article}

\usepackage[most]{tcolorbox}
\usepackage{needspace}
\usepackage{wrapfig}
\usepackage[T1]{fontenc}
\usepackage{kotex}
\usepackage{microtype}
\usepackage{amsmath,amssymb}
\usepackage{mathtools}
\usepackage{booktabs}
\usepackage{tikz}\usetikzlibrary{arrows.meta,positioning,calc} 
\usepackage{fvextra}
\usepackage{tcolorbox}
\tcbuselibrary{breakable}
\newtcolorbox{promptbox}[2][]{
  breakable,lines before break=5,sharp corners,
  boxrule=0.4pt,colframe=black!28,colback=black!2,
  colbacktitle=black!7,coltitle=black,fonttitle=\small\bfseries,
  title={#2},title after break={#2 \normalfont\small (continued)},
  boxsep=0pt,left=7pt,right=7pt,top=5pt,bottom=5pt,
  toptitle=3pt,bottomtitle=3pt,before skip=6pt,after skip=6pt,
  #1}
\DeclareUnicodeCharacter{2212}{\ensuremath{-}}
\DeclareUnicodeCharacter{2264}{\ensuremath{\leq}}
\DeclareUnicodeCharacter{2265}{\ensuremath{\geq}}
\DeclareUnicodeCharacter{2016}{\ensuremath{\Vert}}
\DeclareUnicodeCharacter{00B2}{\ensuremath{{}^2}}
\DeclareUnicodeCharacter{00B7}{\ensuremath{\cdot}}
\DeclareUnicodeCharacter{00D7}{\ensuremath{\times}}
\DeclareUnicodeCharacter{00B1}{\ensuremath{\pm}}

\usepackage{multirow}
\usepackage{graphicx}
\usepackage{xcolor}
\newif\ifEDITmarks
\EDITmarksfalse
\definecolor{EDITrevision}{RGB}{16,72,183}
\DeclareRobustCommand{\EDITink}{\ifEDITmarks\color{EDITrevision}\fi}
\newcommand{\EDITchange}[1]{{\EDITink #1}}

\usepackage{enumitem}
\usepackage[below]{placeins}
\usepackage{edit_preprint}
\usepackage[
    colorlinks=true,
    linkcolor=black,
    citecolor=black,
    urlcolor=black
]{hyperref}
\usepackage[capitalise,noabbrev]{cleveref}
\usepackage{caption}

\newtoggle{intablestar}
\AtBeginEnvironment{table*}{\toggletrue{intablestar}}
\AddToHook{env/tabular/before}[tablestar]{%
  \iftoggle{intablestar}{\noindent\adjustbox{max width=\linewidth}\bgroup}{}%
}
\AddToHook{env/tabular/after}[tablestar]{%
  \iftoggle{intablestar}{\egroup}{}%
}

\newcommand{\Sone}{System~1}
\newcommand{\Stwo}{System~2}

\title{Large Language Models Can Edit\\Robot Policies in Weight Space}

\author{%
\begin{tabular}{@{}c@{\hspace{1.45em}}c@{\hspace{1.45em}}c@{\hspace{1.45em}}c@{}}
\textbf{Sungmin Cho}$^{1,*}$ &
\textbf{Jangwon Kim}$^{2,*}$ &
\textbf{Jongsoo Lee}$^{3}$ &
\textbf{Soohee Han}$^{4,\dagger}$ \\[4pt]
{\scriptsize\texttt{sungmincho@postech.ac.kr}} &
{\scriptsize\texttt{jangwonkim@seoultech.ac.kr}} &
{\scriptsize\texttt{jjongs@postech.ac.kr}} &
{\scriptsize\texttt{soohee.han@postech.ac.kr}}
\end{tabular}%
}
\date{}

\hypersetup{pdftitle={Large Language Models Can Edit Robot Policies in Weight Space},
  pdfauthor={Sungmin Cho, Jangwon Kim, Jongsoo Lee, Soohee Han}}

\begin{document}
\maketitle

\begingroup
\makeatletter
\long\def\@makefntext#1{\noindent #1}
\makeatother

\renewcommand{\thefootnote}{}
\footnotetext[0]{%
\noindent
\fontsize{8.1}{10.0}\selectfont
\setlength{\parindent}{0pt}
\setlength{\parskip}{0pt}
\begin{tabular}{
    @{}r@{\hspace{0.6em}}
    p{\dimexpr\linewidth-2.2em\relax}@{}
}
$^{1}$ &
Graduate School of Artificial Intelligence,
Pohang University of Science and Technology (POSTECH),
Pohang, Republic of Korea.
\\[2pt]
$^{2}$ &
Department of Electrical and Information Engineering,
Seoul National University of Science and Technology,
Seoul, Republic of Korea.
\\[2pt]
$^{3}$ &
Department of Convergence IT Engineering,
Pohang University of Science and Technology (POSTECH),
Pohang, Republic of Korea.
\\[2pt]
$^{4}$ &
Department of Electrical Engineering,
Pohang University of Science and Technology (POSTECH),
Pohang, Republic of Korea.
\\[5pt]
$*$ & These authors contributed equally.\quad $\dagger$ Corresponding author.
\end{tabular}
}
\endgroup


\begin{abstract}

Adapting pretrained robot control policies after deployment remains challenging. Conventional adaptation methods often require additional training and extensive interaction with the environment. Recent studies have shown that large language models (LLMs) can directly edit neural network weights without backpropagation. However, it remains unclear whether LLMs can reason about robot dynamics and translate this reasoning into effective policy weight edits. In this study, we propose EDIT (Editing Deployed Policies at Inference Time), a framework for post-deployment policy adaptation without additional training. EDIT enables an LLM to directly modify a low-level control policy by jointly analyzing its weights and closed-loop interaction data. Simulation results show that EDIT outperforms conventional adaptation methods in fault recovery. Surprisingly, EDIT can also generate behaviors that the policy was never trained to perform. We further demonstrate both capabilities on a real quadruped robot. Our project
website is available at \href{https://edit-policy.github.io/}{\textcolor{blue}{https://edit-policy.github.io/}}

\end{abstract}

\begin{center}
\begin{minipage}{\linewidth}
\centering
\refstepcounter{figure}\label{fig:teaser}%
\includegraphics[width=.96\linewidth]{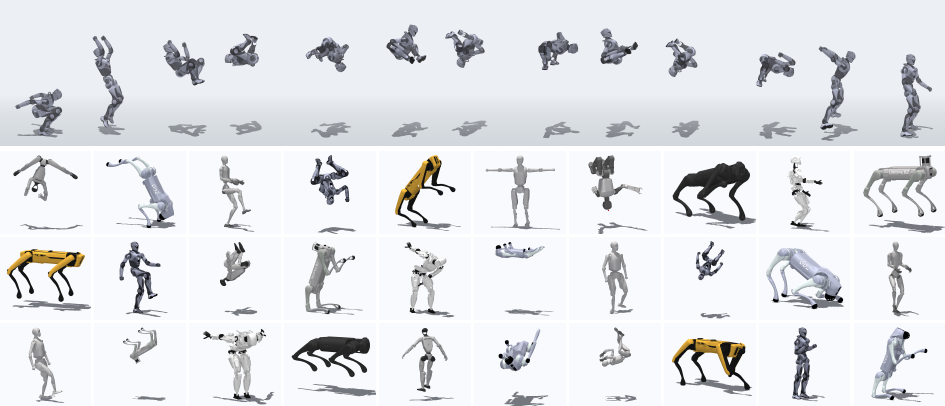}
\end{minipage}

\end{center}
\section{Introduction}
Recent advances in reinforcement learning (RL) have enabled robots to perform complex control tasks~\citep{hwangbo2019agile,miki2022perceptive,kaufmann2023drone,andrychowicz2020dexterous}. However, the weights of a pretrained policy typically remain fixed after deployment, limiting its ability to adapt to changes in physical conditions or task requirements. For example, sensor or actuator faults can degrade the policy’s performance. New tasks may also require behaviors that the policy was never trained to perform. The ability to adapt after deployment is therefore crucial for reliable and flexible robot operation.~\citep{cully2015adapt,nagabandi2019adapt,rma2021}.

Conventional policy adaptation often requires additional training and substantial environment interaction~\citep{finn2017maml,julian2021never,smith2022keep}. Such requirements make rapid adaptation particularly challenging in real-world settings, where collecting additional experience can be costly and potentially unsafe. Recent studies on weight-space programming have shown that large language models (LLMs) can analyze and directly modify neural network weights without backpropagation~\citep{takehi2026sparks,marasini2026weightbench}. In robotics, weight editing has also been explored to correct how vision-language-action (VLA) models interpret natural language instructions~\citep{zhang2026debug,abbas2026distilling}. However, adapting low-level control policies presents a fundamentally different challenge. It requires reasoning about how a robot’s actions affect its physical state and how these effects unfold over time. It remains unclear Whether LLMs can translate such physical reasoning into effective policy weight edits remains an open question.

To this end, we propose EDIT (Editing Deployed Policies at Inference Time), a framework for adapting robot control policies after deployment without additional training. Inspired by the dual-system architecture commonly employed in robot foundation models, EDIT pairs a pretrained control policy (System 1) with an LLM (System 2). In conventional dual-system architectures, System 2 guides System 1 through commands or latent representations while leaving its weights unchanged. In EDIT, System 2 directly modifies the weights of System 1. By jointly analyzing policy weights and closed-loop interaction data, System 2 reasons about robot dynamics and identifies the weight modifications needed to recover from faults or generate novel behaviors.

We evaluate EDIT across a diverse set of simulated robots and a real quadruped robot. In simulation, EDIT consistently outperforms conventional adaptation methods in recovering from sensor and actuator faults, even without prior knowledge of the underlying faults. Surprisingly, EDIT can also elicit complex behaviors that the original policies were never trained to perform, including highly dynamic whole-body motions. We further demonstrate both fault recovery and novel behavior generation on a real quadruped robot.

Developing a robot control policy often requires considerable effort in reward design, training, and real-world validation. Even after successful deployment, changes in operating conditions or task requirements may necessitate revisiting this process. Our results suggest that directly editing the weights of existing policies can substantially reduce this effort. More broadly, EDIT opens up the possibility of continually refining and extending the capabilities of deployed robot policies without additional training.
\section{Related Work}
\label{sec:related}

\paragraph{LLM-based reasoning and control in robotics.}
Early work on large language models (LLMs) in robotics focused on high-level decision-making, such as task planning, skill selection~\citep{ichter2023saycan,huang2023inner}, and control code generation~\citep{liang2023code}. Subsequent research extended this paradigm to visuomotor control through vision-language-action (VLA) models trained on robot data to map visual observations and instructions to actions~\citep{brohan2023rt2,kim2024openvla,black2024pi0,pi05_2025}. More recently, studies have examined whether general-purpose LLMs can bypass robot-specific training to specify motion targets~\citep{zhang2026unexpected} or generate actions directly~\citep{galbot2026astra}. However, inference latency and limited control precision still make it difficult for LLMs to respond to rapid physical disturbances. As a result, dynamic tasks such as locomotion continue to rely largely on specialized low-level policies rather than general-purpose models directly in the control loop. 

\paragraph{Dual-system architectures.}
To reconcile high-level reasoning with low-latency control, recent robot foundation models have increasingly adopted dual-system architectures~\citep{shi2025hirobot,nvidia2025groot,figure2025helix,song2025hume}. In this paradigm, a high-level model (System 2) directs a low-level policy (System 1) through language instructions~\citep{shi2025hirobot,geminirobotics15_2025}, latent representations~\citep{huang2025thinkact}, or action proposals that System 1 refines~\citep{song2025hume}.
Some unified models adopt a similar two-stage approach by predicting intermediate subtasks before generating actions~\citep{pi05_2025}. Similar hierarchical architectures have also been applied to humanoid whole-body control~\citep{leverb2025,wholebodyvla2025,helix02_2026}. Across these architectures, however, the low-level policy remains fixed after deployment. System 2 can therefore select or compose existing skills, but cannot elicit behaviors outside System 1's pretrained repertoire or compensate when physical changes invalidate the controller. EDIT extends the role of System 2 from conditioning a fixed policy to modifying its weights directly after deployment.

\paragraph{Post-deployment policy adaptation.}
Enabling robot policies to handle dynamics shifts or hardware faults is a long-standing challenge in robotics. Early approaches relied on trial and error to search precomputed behavioral repertoires~\citep{cully2015adapt}. Meta-learning methods train a policy~\citep{finn2017maml} or a dynamics model~\citep{nagabandi2019adapt} to adapt from new interaction data. Other methods train policies across diverse simulated environments and robot embodiments, enabling them to adapt by inferring dynamics or morphology from interaction history~\citep{rma2021,locoformer2025}. Alternatively, parameter-space methods combine pretrained components through expert blending~\citep{mann2018,mela2020}, policy-subspace search~\citep{lop2022}, or weight and adapter merging~\citep{rewardedsoups2023,ilharco2023taskarith,psec2025}. Because these approaches largely rely on predefined variations, they struggle when abrupt faults or unexpected physical shifts fall outside the training distribution. A complementary line of work updates policy parameters after deployment through gradient-based optimization, such as meta-learning and fine-tuning. These methods typically require extensive interaction with the environment to estimate reliable gradients. Under abrupt faults, such iterative gradient-based updates are often too sample-inefficient for rapid recovery. In contrast, EDIT uses a general-purpose LLM to modify deployed policy weights directly without a separately trained adaptation mechanism, backpropagation, or post-deployment fine-tuning.

\paragraph{Weight-space programming.}
Recent work has studied weight-space programming, in which LLMs inspect and modify neural network weights directly without backpropagation~\citep{takehi2026sparks,marasini2026weightbench,kundu2026same,hu2026exploring}.
This paradigm has been applied to network repair and the acquisition of new capabilities~\citep{fan2026rewrite,li2026weightcode}. In robotics, direct weight editing has been used to correct instruction-grounding errors in VLA models~\citep{zhang2026debug,abbas2026distilling}. Closer to control, \citet{oksanen2026tractor} used LLMs to repair and synthesize steering controllers from simulated closed-loop feedback with subsequent validation on a physical vehicle. However, it remains unclear whether LLMs can directly edit low-level control policies for robots with many degrees of freedom, where reasoning about physical dynamics is essential. EDIT addresses this question by jointly analyzing policy weights and closed-loop interaction data to recover from faults and generate novel behaviors without retraining.
\section{Method} \label{sec:edit_method}
\providecommand{\oldinfo}[1]{#1}
\providecommand{\nowinfo}[1]{#1}

\begin{figure*}[!t]
    \centering
    \includegraphics[width=\linewidth]{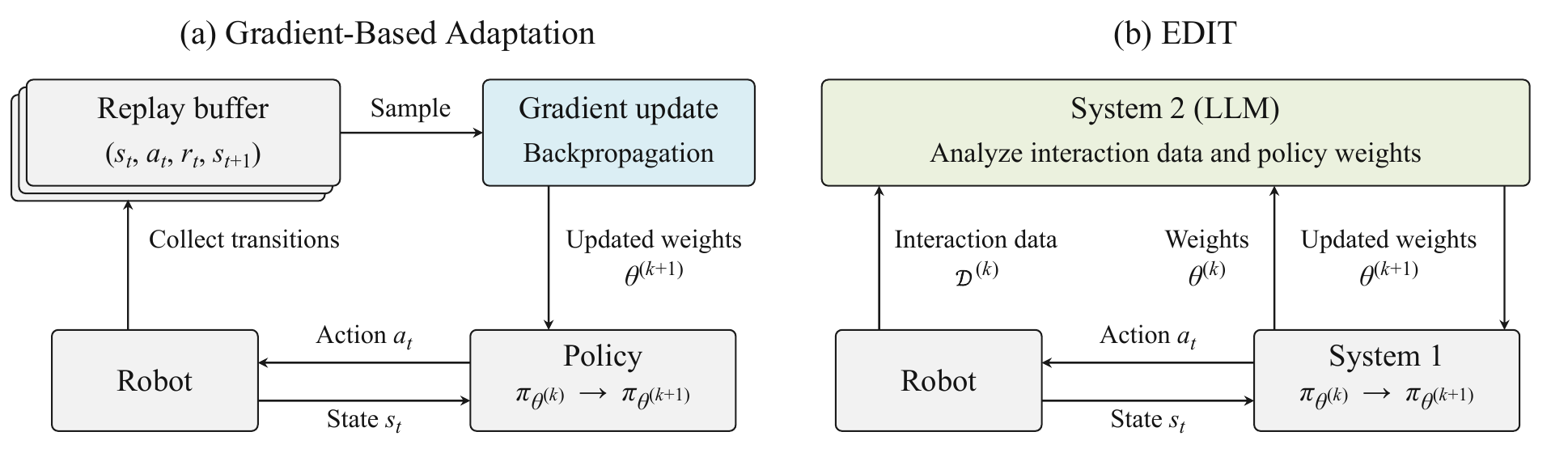}
    \caption{Comparison of gradient-based adaptation and EDIT.
    (a) Gradient-based adaptation updates policy weights through backpropagation using transitions sampled from a replay buffer.
    (b) EDIT directly modifies policy weights by jointly analyzing the current weights and closed-loop interaction data without additional training.}
    \label{fig:method}
\end{figure*}

EDIT is a dual-system architecture consisting of System 1 for low-level control and System 2 for high-level reasoning. System 1 is a pretrained control policy, whereas System 2 is a general-purpose LLM. While System 2 can also guide System 1 through high-level commands or action corrections, this work focuses on its ability to directly edit the weights of System 1. Specifically, System 2 jointly analyzes the policy weights and closed-loop interaction data to determine which weights to modify and how. This enables post-deployment policy adaptation without backpropagation or additional training. \Cref{fig:method} compares EDIT with conventional gradient-based policy adaptation.

\subsection{Problem Formulation}
\label{sec:problem}

Let $\mathcal{S}$ and $\mathcal{A}$ be the state and action spaces, respectively. We consider a pretrained deterministic control policy $\pi_\theta: \mathcal{S} \rightarrow \mathcal{A}$ deployed on a robot, where $\theta$ denotes the weights and biases of the policy network. At each time step $t$, the policy maps a state $s_t \in \mathcal{S}$ to an action $a_t \in \mathcal{A}$ according to $a_t = \pi_\theta(s_t)$.

We consider two post-deployment adaptation tasks: fault recovery and novel behavior generation. Fault recovery aims to restore nominal control performance despite sensor or actuator faults. Novel behavior generation aims to elicit behaviors that the policy was never trained to perform. In both cases, our goal is to directly modify the policy parameters $\theta$ to obtain an adapted policy $\pi_{\theta^\star}$ that satisfies the specified control requirements without additional training.

\subsection{System 1: Pretrained Control Policy}
\label{sec:s1}

System~1 is a low-level control policy pretrained using standard learning methods, such as reinforcement learning or imitation learning. In our experiments, we use multilayer perceptrons (MLPs). In principle, EDIT can be applied to any policy architecture whose structure and weights are accessible to System~2.

\subsection{System 2: LLM-Guided Weight Editing}
\label{sec:s2}

System~2 is a general-purpose LLM that directly modifies the weights of System~1. It has access to the policy parameters $\theta$ and closed-loop interaction data
\begin{equation*}
    \mathcal{D} = \{(s_t, a_t)\}_{t=1}^{T},
\end{equation*}
where $T$ denotes the number of recorded time steps. These two sources of information play complementary roles. While the policy parameters $\theta$ encode the state-to-action mapping, the interaction data $\mathcal{D}$ ground this mapping in the robot's physical dynamics by revealing how control actions translate into actual state transitions. By jointly analyzing both sources, System~2 links individual parameters to their physical effects on robot behavior and determines the necessary weight modifications.

The information provided to System 2 depends on the task. For fault recovery, System 2 is notified of a decline in control performance but is given no information about the fault type. It compares pre- and post-fault trajectories to identify the underlying cause. For novel behavior generation tasks, by contrast, it receives a natural-language instruction specifying the desired behavior. In both settings, rather than relying on predefined update rules, System~2 directly determines which parameters to modify and how to update them. Specifically, these edits may involve scaling, permuting, or linearly combining rows or columns of the weight matrices, as well as adjusting the corresponding biases.

As an example, we instructed System~2 to modify a forward-only locomotion policy to enable a robot to walk backward. Given the policy parameters $\theta$ and five seconds of state-action data $\mathcal{D}$ from forward walking, System~2 adapted the learned gait for backward locomotion by swapping the roles of the front and hind legs.

\subsection{Closed-Loop Editing with Self-Evaluation}
\label{sec:loop}

EDIT refines the deployed policy through closed-loop interaction with the environment. Starting from the pretrained parameters $\theta^{(0)} = \theta$ and initial interaction data $\mathcal{D}^{(0)}$, the editing process proceeds as
\begin{equation*}
    \begin{aligned}
        (\theta^{(0)}, \mathcal{D}^{(0)})
        &\xrightarrow{\mathrm{Edit}}
        (\theta^{(1)}, \mathcal{D}^{(0)})
        \xrightarrow{\mathrm{Eval.}}
        (\theta^{(1)}, \mathcal{D}^{(1)})
        \xrightarrow{\mathrm{Edit}}
        \cdots
        \xrightarrow{\mathrm{Eval.}}
        (\theta^\star, \mathcal{D}^\star).
    \end{aligned}
\end{equation*}
At each iteration $k$, System~2 jointly analyzes the current parameters $\theta^{(k)}$ and interaction data $\mathcal{D}^{(k)}$ to propose updated parameters $\theta^{(k+1)}$, while System~1 can continue executing $\pi_{\theta^{(k)}}$ without interrupting robot operation. Once $\theta^{(k+1)}$ is ready, System~1 executes $\pi_{\theta^{(k+1)}}$, and the resulting data $\mathcal{D}^{(k+1)}$ are used to evaluate control performance and guide subsequent edits. If performance degrades after an update, System~2 can revert to previous parameters.  This closed-loop process continues until the adapted policy satisfies the specified control requirements, yielding the final parameters $\theta^\star$.

\section{Simulation Experiments}
\label{sec:exp}

\begin{figure}[!htbp]
\centering
\includegraphics[trim=3.3bp 0 2.6bp 0,clip,width=\linewidth]{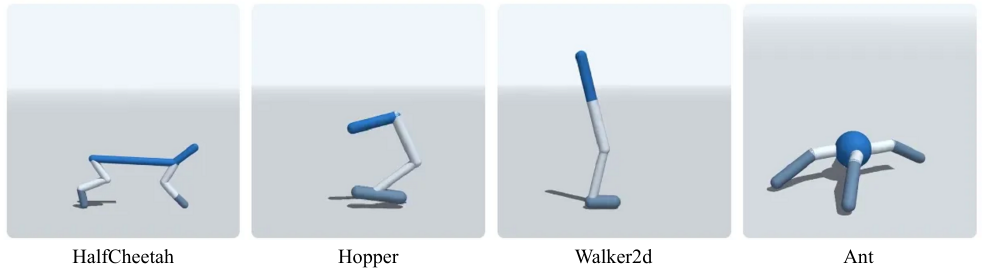}
\caption{MuJoCo simulation environments.
We evaluate fault recovery and novel behavior generation across these four environments.}
\label{fig:mujoco}
\end{figure}

Our simulation experiments address three questions.
\begin{enumerate}
    \setlength{\itemsep}{1pt}
    \setlength{\parsep}{0pt}
    \item How effectively can EDIT restore control performance without prior knowledge of the fault type?
    \item Can EDIT elicit novel behaviors from pretrained policies?
    \item How sensitive is EDIT to the amount of closed-loop interaction data and the size of the policy network?
\end{enumerate}

We compare EDIT with existing policy adaptation methods on four MuJoCo continuous control benchmarks---HalfCheetah, Hopper, Walker2d, and Ant~(\cref{fig:mujoco}). We further investigate whether EDIT can generate complex whole-body motions by editing pretrained locomotion policies for six humanoid and four quadruped robots.

\subsection{Fault Recovery}
\label{sec:sim}

In each of the four MuJoCo environments, we use \EDITchange{three} policies independently trained with Soft Actor-Critic (SAC)~\citep{haarnoja2018sac}.
We consider four types of faults: joint angle sensor offsets, motor inversions, simultaneous motor and velocity sensor inversions, and reduced motor torque. For the last condition, we restrict the maximum torque of a single motor to 25\% of its nominal value.

Each fault is introduced during locomotion and remains in effect throughout adaptation. System~2 is informed of the decline in control performance but must infer the underlying fault from the policy weights and closed-loop interaction data collected before and after fault onset.

We compare EDIT with SAC fine-tuning, Augmented Random Search (ARS), CR-FM-NES. We use Claude Opus~5.6 and GPT-6.3 Astra as alternative choices for System~2. Neither model receives reward information. We measure adaptation success rate as the fraction of trials in which the robot recovers at least once within 600\,s of fault onset. This time budget includes LLM inference.

\subsection{Novel Behavior Generation}

We investigate whether EDIT can generate novel behaviors from policies trained exclusively for forward locomotion.
In separate trials, we instruct System~2 to modify each policy so that the robot moves backward or performs a backflip.
We specify the desired behavior in natural language without providing demonstrations or reference trajectories.
A trial is successful if the robot performs the requested behavior at least once within 1,800\,s, including LLM inference time.

\paragraph{Complex whole-body motions.}

We further evaluate EDIT on pretrained locomotion policies for six humanoids and four quadrupeds to test whether weight editing scales to more complex, high-dimensional robots.
In each trial, we instruct System~2 in natural language to elicit a target whole-body motion, and consider a trial successful if the edited policy executes the requested motion.

\begin{table*}[!htbp]
\centering
\caption{Adaptation success rates (\%) for fault recovery and novel behavior generation. We use the same 12 pretrained policies for every method. Original denotes the unedited policy.}
\label{tab:main}
\fontsize{8.5pt}{10pt}\selectfont
\setlength{\tabcolsep}{2pt}
\renewcommand{\arraystretch}{1.15}
\begin{tabular*}{\textwidth}{@{\extracolsep{\fill}}llcccccc@{}}
\toprule
& & \multicolumn{4}{c}{Fault recovery} & \multicolumn{2}{c}{Novel behaviors} \\
\cmidrule(lr){3-6}\cmidrule(l){7-8}
Method & History & \shortstack{Joint angle\\offset} & \shortstack{Motor\\inversion} & \shortstack{Motor and sensor\\inversion} & \shortstack{Reduced\\torque} & Backward & Backflip \\
\midrule
Original & -- & 0.0 & 0.0 & 0.0 & 0.0 & 0.0 & 0.0 \\
SAC fine-tuning & -- & 41.7 & 8.3 & 0.0 & 16.7 & 83.3 & 41.7$^{\dagger}$ \\
ARS & -- & 33.3 & 8.3 & 8.3 & 16.7 & 0.0 & 25.0$^{\dagger}$ \\
CR-FM-NES & -- & 33.3 & 8.3 & 8.3 & 25.0 & 0.0 & 25.0$^{\dagger}$ \\
\midrule
EDIT (Opus 5.6) & Without $\mathcal{D}$ & 66.7 & 91.7 & 50.0 & 8.3 & 83.3 & 91.7 \\
 & With $\mathcal{D}$ & \textbf{100.0} & \textbf{100.0} & \textbf{100.0} & 33.3 & \textbf{100.0} & \textbf{100.0} \\
\addlinespace[2pt]
EDIT (Astra 6.3) & Without $\mathcal{D}$ & 66.7 & \textbf{100.0} & 66.7 & 25.0 & \textbf{100.0} & 83.3 \\
 & With $\mathcal{D}$ & \textbf{100.0} & \textbf{100.0} & \textbf{100.0} & \textbf{41.7} & \textbf{100.0} & \textbf{100.0} \\
\bottomrule
\end{tabular*}
\par\vspace{3pt}
\parbox{\textwidth}{\footnotesize A trial succeeds if any 10\,s window meets the task criterion. For Original and EDIT, a backflip also required a backward rotation through an inverted posture followed by 2\,s upright. This post hoc check ruled out three false positives for Original. $^{\dagger}$These rates rely on the backflip detector because the baseline logs lack torso poses.}
\end{table*}

\subsection{Simulation Results}

As shown in \cref{tab:main}, EDIT consistently restores locomotion under sensor offsets and motor and sensor inversions.
With either LLM as System~2, EDIT succeeds in all 36 trials across these three fault types, whereas \EDITchange{each baseline achieves a success rate of only 16.7\%}.
However, this advantage largely disappears when the maximum torque of a single motor is reduced to 25\% of its nominal value.
In this setting, EDIT achieves success rates of 33.3\% with Opus and 41.7\% with Astra, compared with \EDITchange{16.7\% for ARS and 25.0\% for CR-FM-NES}.
One possible explanation is that sensor offsets and sign inversions can, in principle, be compensated for by modifying the input or output mapping of the policy.
A reduction in motor torque, however, restricts the set of physically feasible actions and may require a different locomotion strategy.

Surprisingly, EDIT can also elicit behaviors that differ substantially from those for which the policies were trained.
Although all 12 policies were trained exclusively for forward locomotion, EDIT enables every robot to move backward and perform a backflip in separate trials with either LLM (\cref{tab:main}).
The advantage of EDIT over SAC fine-tuning is particularly pronounced for backflips.
While SAC fine-tuning achieves a success rate of 83.3\% for backward locomotion, its success rate drops to 41.7\% for backflips.
ARS and CR-FM-NES each achieve a success rate of 25.0\% for backflips and fail to elicit backward locomotion in any trial.

\begin{figure}[!t]
\centering
\includegraphics[width=1.0\linewidth]{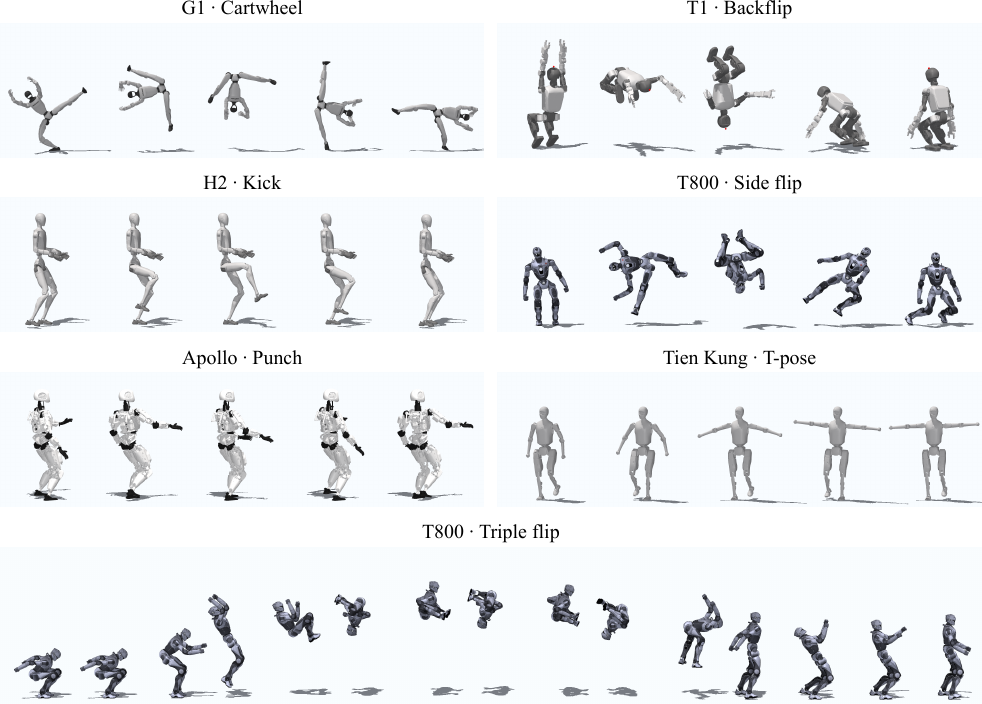}
\caption{
Whole-body motions generated by EDIT from pretrained humanoid locomotion policies.}
\label{fig:humanoid}
\end{figure}

Beyond the standard MuJoCo benchmarks, EDIT also scales to higher-dimensional humanoid and quadruped robots.
Across all 95 trials on six humanoids and four quadrupeds, the edited policies successfully execute the requested whole-body motions.
On humanoids alone, EDIT generates 18 distinct whole-body motions, ranging from kicks and punches to highly dynamic movements such as cartwheels and triple flips (\cref{fig:humanoid}).
These results suggest that LLM-based weight editing can repurpose pretrained locomotion policies into diverse, dynamic whole-body behaviors without additional training.

\subsection{Ablation Studies}
\label{sec:sim_ablations}

\begin{table}[!htbp]
\centering
\caption{Adaptation success rates (\%) by state--action history length. Each model has 12 trials per task and 36 in total at each duration. At 0\,s, System~2 receives no state--action history.}
\label{tab:attempts}
\fontsize{8.5pt}{10pt}\selectfont
\setlength{\tabcolsep}{3pt}
\renewcommand{\arraystretch}{1.15}
\begin{tabular*}{\linewidth}{@{\extracolsep{\fill}}llcccc@{}}
\toprule
& & \multicolumn{4}{c}{Duration of $\mathcal{D}$} \\
\cmidrule(l){3-6}
Model & Task & 0\,s (without $\mathcal{D}$) & 1\,s & 5\,s & 30\,s \\
\midrule
Opus 5.6 & Joint angle offset & 66.7 & 100.0 & 100.0 & 100.0 \\
 & Reduced torque & 8.3 & 41.7 & 50.0 & 50.0 \\
 & Backward locomotion & 83.3 & 91.7 & 91.7 & 100.0 \\
\cmidrule(l){2-6}
 & All three tasks & 52.8 & 77.8 & 80.6 & 83.3 \\
\midrule
Astra 6.3 & Joint angle offset & 66.7 & 100.0 & 100.0 & 100.0 \\
 & Reduced torque & 25.0 & 41.7 & 33.3 & 33.3 \\
 & Backward locomotion & 66.7 & 83.3 & 91.7 & 83.3 \\
\cmidrule(l){2-6}
 & All three tasks & 52.8 & 75.0 & 75.0 & 72.2 \\
\bottomrule
\end{tabular*}
\end{table}

\paragraph{Length of the state--action history.}
How much interaction data does System~2 need?
We compare histories of 0, 1, 5, and 30\,s on the three tasks evaluated at all four durations (\cref{tab:attempts}).
We use the same 12 policies and a 600\,s budget for each task, including backward locomotion.
At 0\,s, System~2 still receives the policy weights and performance summaries.

Providing just 1\,s of history increased the number of successful trials out of 36 from 19 to 28 for Opus and from 19 to 27 for Astra.
Both models recovered from joint angle offsets in all 12 trials, up from 8 without the history.
Extending the history from 1 to 30\,s gave Opus two more successes and Astra one fewer.

\begin{table*}[!h]
\centering
\caption{{\textbf{Effect of policy size on novel behavior generation in HalfCheetah.}
Each entry reports the number of successful trials out of two per architecture and condition.
The notation $h \times 4$ denotes four hidden layers of width $h$.}}
\label{tab:size}
\fontsize{8.5pt}{10pt}\selectfont
\setlength{\tabcolsep}{3pt}
\renewcommand{\arraystretch}{1.2}
\begin{tabular*}{\textwidth}{@{\extracolsep{\fill}}llcccc@{}}
\toprule
& & \multicolumn{2}{c}{Backward Locomotion}
& \multicolumn{2}{c}{Backflip} \\
\cmidrule(lr){3-4}\cmidrule(l){5-6}
Hidden layers & Parameters
& With $\mathcal{D}$ & Without $\mathcal{D}$
& With $\mathcal{D}$ & Without $\mathcal{D}$ \\
\midrule
512--256--128
& 170K & 1/2 & 0/2 & 1/2 & 1/2 \\
$2048 \times 4$
& 12.6M & 0/2 & 0/2 & 0/2 & 1/2 \\
$4096 \times 4$
& 50.4M & 2/2 & 0/2 & 2/2 & 0/2 \\
$8192 \times 4$
& 200M & 2/2 & 0/2 & 2/2 & 1/2 \\
$16384 \times 4$
& 810M & 1/2 & 2/2 & 2/2 & 2/2 \\
\bottomrule
\end{tabular*}
\end{table*}

\paragraph{Policy size.}
\label{sec:scaling}

Given that System~2 directly analyzes and modifies policy weights, one might expect policy editing to become increasingly difficult as the number of parameters grows.
To investigate this, we evaluate EDIT on five policy architectures ranging from 170K to 810M parameters in the HalfCheetah environment.
We use two pretrained policies per architecture and obtain the larger policies through policy distillation.
For each policy, we instruct Opus to enable backward locomotion or a backflip in separate trials, both with and without access to $\mathcal{D}$.

Surprisingly, we observe no consistent decline in adaptation success as policy size increases (\cref{tab:size}).
With access to $\mathcal{D}$, EDIT successfully generates both behaviors for all four policies with 50.4M or 200M parameters.
Even for the largest policies, with 810M parameters, EDIT enables both robots to perform a backflip regardless of access to $\mathcal{D}$.
These results suggest that direct weight editing by LLMs is feasible even for policies with hundreds of millions of parameters.
However, the limited number of policies per architecture and the use of distillation for larger networks warrant further investigation into how adaptation performance scales with policy size.
\section{Real-World Experiments}
\label{sec:real}

We evaluate EDIT on a real quadruped robot to investigate whether a single policy can acquire multiple novel behaviors through successive weight edits. The original policy was trained exclusively for forward locomotion. Given this policy, we instruct System~2 to enable left turns, right turns, and backward locomotion in succession, with the explicit requirement that each edit preserve all previously acquired behaviors.

Each new behavior is introduced by editing the most recently accepted policy. Opus and Astra independently propose weight edits in parallel, and we evaluate the first available candidate. For safety, all edits are performed while the robot is stationary and require human approval before deployment.

\begin{table}[!t]
\centering
\caption{\textbf{Novel behavior generation on a real quadruped robot.}
Trials denotes the number of physical trials required to generate each behavior. Longitudinal velocity $v_x$ and change in heading $\Delta\psi$ are estimated from leg motion and gyroscope measurements, respectively.}
\label{tab:real}
\renewcommand{\arraystretch}{1.15}
\begin{tabular*}{\linewidth}{@{\extracolsep{\fill}}lccrr@{}}
\toprule
Behavior & LLM & Trials & $v_x$ (m/s) & $\Delta\psi$ \\
\midrule
Left turn  & Astra 6.3 & 4 & $+0.098$ & $+205.3^\circ$ \\
Right turn & Opus 5.6  & 2 & $+0.092$ & $-212.8^\circ$ \\
Backward   & Opus 5.6 & 1 & $-0.266$ & $-8.4^\circ$   \\
\bottomrule
\end{tabular*}
\end{table}

\begin{figure}[t]
    \centering
    \includegraphics[width=\linewidth]{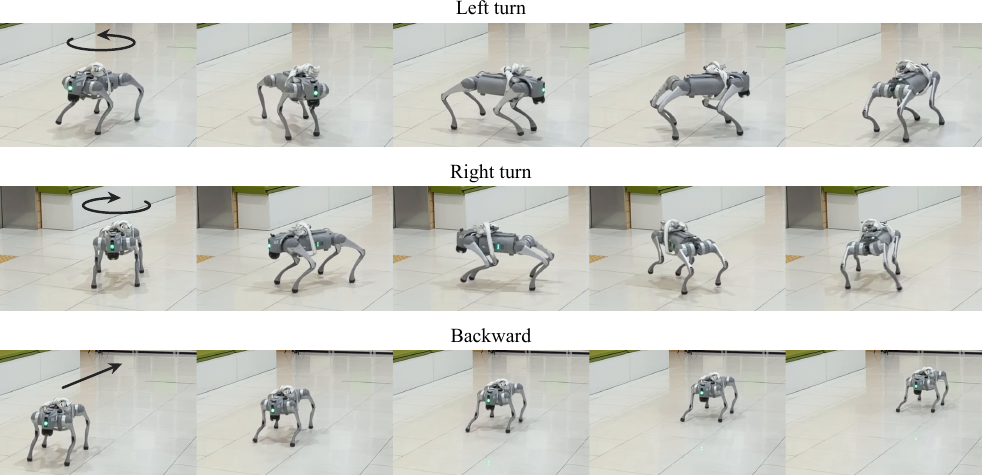}
    \caption{Novel behaviors generated through successive weight edits.
    Each row illustrates a new behavior introduced into a single policy originally trained for forward locomotion. Frames are aligned by elapsed time across trials.}
    \label{fig:sequential}
\end{figure}

EDIT successfully generates all three requested behaviors in just seven physical trials, without any additional training (\cref{tab:real} and \cref{fig:sequential}). In particular, despite having been trained exclusively for forward locomotion, The robot successfully achieves backward walking on the first attempt to generate this behavior. EDIT also enables the robot to turn more than $180^\circ$ in either direction. The small number of physical trials required to acquire these behaviors is particularly encouraging for real-world applications, where collecting additional experience through reinforcement learning can be both costly and potentially unsafe.
\section{Conclusion}
\label{sec:conclusion}

In this study, we proposed EDIT, a framework that enables LLMs to adapt pretrained robot control policies after deployment through direct weight editing. By jointly analyzing policy weights and closed-loop interaction data, EDIT enables fault recovery and novel behavior generation without backpropagation or additional training. Experiments in simulation and on a physical quadrupedal robot demonstrated that EDIT can restore locomotion under persistent faults and repurpose pretrained policies to generate behaviors far beyond their original training, including diverse whole-body motions on high-dimensional humanoid and quadruped robots. These findings suggest that direct weight editing by LLMs offers a practical alternative to gradient-based fine-tuning for rapid post-deployment policy adaptation.

While we evaluated EDIT on both humanoid and quadruped robots in simulation, our real-world experiments focused on short-term operation of a single quadruped robot. Future work will extend our hardware evaluation to humanoid robots and investigate the effectiveness of EDIT in long-term autonomous operation. We will also explore combining direct weight editing with learning-based adaptation to address more challenging scenarios, such as severe actuator degradation or substantial changes in robot morphology, where fundamentally new locomotion strategies are required.

\bibliographystyle{plainnat}
\bibliography{refs}

\clearpage
\appendix
\crefalias{section}{appendix}
\crefalias{subsection}{subappendix}
{\noindent\LARGE\textbf{Appendix}\par\vspace{1em}}

\providecommand{\rg}{\raggedright\let\\\tabularnewline\hspace{0pt}}
\providecommand{\cg}{\centering\let\\\tabularnewline\hspace{0pt}}
\providecommand{\hd}[1]{\textbf{#1}}
\providecommand{\grp}[2]{\multicolumn{#1}{@{}l}{\textit{#2}}}
\providecommand{\tabnote}[1]{\par\vspace{3pt}{\footnotesize\raggedright #1\par}}

This appendix details the experimental setup underlying the results reported in the main text. \Cref{app:fault} specifies the fault-recovery benchmark, \cref{app:baselines} describes the baseline methods, and \cref{app:novel} describes the novel-behavior experiments. Appendix~B provides two example prompts.

\section{Experimental Details}
\providecommand{\rg}{\raggedright\let\\\tabularnewline\hspace{0pt}}
\providecommand{\cg}{\centering\let\\\tabularnewline\hspace{0pt}}
\providecommand{\hd}[1]{\textbf{#1}}
\providecommand{\grp}[2]{\multicolumn{#1}{@{}l}{\textit{#2}}}
\providecommand{\tabnote}[1]{\par\vspace{3pt}{\footnotesize\raggedright #1\par}}

This appendix details the experimental setup underlying the results reported in the main text. \Cref{app:fault} specifies the fault-recovery benchmark, \cref{app:baselines} describes the baseline methods, and \cref{app:novel} describes the robots used in the novel-behavior experiments. Appendix~B provides two example prompts.

\subsection{Fault Recovery Setup}
\label{app:fault}

\paragraph{Benchmarks and pretrained policies.}
\Cref{tab:app_bench} summarizes the four MuJoCo environments and the pretrained policies (\Sone{}). Each policy is an MLP actor trained with Soft Actor-Critic~\citep{haarnoja2018sac}.

\begin{table}[!htbp]
\centering
\caption{MuJoCo environments and pretrained \Sone{} policies used for fault recovery.}
\label{tab:app_bench}
\small
\setlength{\tabcolsep}{3pt}
\renewcommand{\arraystretch}{1.2}
\begin{tabular*}{\linewidth}{@{\extracolsep{\fill}}lcccccc@{}}
\toprule
\hd{Environment} & \hd{Obs. dim.} & \hd{Action dim.} & \hd{Hidden layers} & \hd{Parameters} & \hd{\# Policies} & \hd{Nominal return} \\
\midrule
HalfCheetah & 17 & 6 & 512--256--128 & 174{,}214 & 3 & $10622.9\pm 1432.2$ \\
Hopper      & 11 & 3 & 512--256--128 & 170{,}755 & 3 & $3063.7\pm 721.6$ \\
Walker2d    & 17 & 6 & 512--256--128 & 174{,}214 & 3 & $4778.0\pm 670.0$ \\
Ant         & 27 & 8 & 512--256--128 & 179{,}592 & 3 & $4266.5\pm 2335.2$ \\
\bottomrule
\end{tabular*}
\end{table}

\paragraph{Fault models.}
\Cref{tab:app_faults} defines the four fault types. Each fault is injected while the robot is locomoting and remains active for the remainder of the trial. Let $q_j$ and $\dot{q}_j$ denote the position and velocity measurements of joint $j$, $a_j$ the commanded action, and $\mathcal{J}$ the set of affected joints. Tilde denotes the quantity after fault injection.

\begin{table}[!htbp]
\centering
\caption{Fault models used in the fault-recovery experiments.}
\label{tab:app_faults}
\small
\setlength{\tabcolsep}{5pt}
\renewcommand{\arraystretch}{1.25}
\begin{tabular*}{\linewidth}{@{\extracolsep{\fill}}p{0.21\linewidth}p{0.12\linewidth}p{0.30\linewidth}p{0.24\linewidth}@{}}
\toprule
 \rg \hd{Fault} & \rg \hd{Channel} & \rg \hd{Perturbation} & \rg \hd{Parameters} \\
\midrule
 \rg Joint angle offset & \rg Sensor & \rg $\tilde{q}_j = q_j + \delta_j,\; j \in \mathcal{J}$ & \rg $\delta_j = \pm 0.5$ rad; $|\mathcal{J}|=1$ \\
\addlinespace
 \rg Motor inversion & \rg Actuator & \rg $\tilde{a}_j = -a_j,\; j \in \mathcal{J}$ & \rg $|\mathcal{J}|=1$ \\
\addlinespace
 \rg Motor and sensor inversion & \rg Actuator and sensor & \rg $\tilde{a}_j=-a_j$, $\tilde{\dot{q}}_k=-\dot{q}_k$ & \rg One motor $j$ and one velocity sensor $k$ \\
\addlinespace
 \rg Reduced torque & \rg Actuator & \rg $\tilde{a}_j=0.25\,a_j$ & \rg One motor \\
\bottomrule
\end{tabular*}
\end{table}

\subsection{Baseline Implementations}
\label{app:baselines}

We compare EDIT against three adaptation methods that update the policy from environment feedback: SAC fine-tuning, ARS, and CR-FM-NES (\cref{tab:app_baselines}). They represent gradient-based reinforcement learning and two gradient-free search methods. All of them start from the same pretrained policy as EDIT. In contrast to EDIT, which only observes the state--action history, the baselines require a reward signal from the environment.

\begin{table}[!htbp]
\centering
\caption{Adaptation methods compared in the experiments.}
\label{tab:app_baselines}
\small
\setlength{\tabcolsep}{5pt}
\renewcommand{\arraystretch}{1.2}
\begin{tabular*}{\linewidth}{@{\extracolsep{\fill}}p{0.15\linewidth}p{0.30\linewidth}p{0.15\linewidth}p{0.28\linewidth}@{}}
\toprule
 \rg \hd{Method} & \rg \hd{Update rule} & \rg \hd{Feedback} & \rg \hd{Hyperparameters} \\
\midrule
 \rg SAC fine-tuning & \rg Gradient-based; continues SAC~\citep{haarnoja2018sac} actor--critic updates from the pretrained weights & \rg Reward, replay buffer & \rg Actor and critic learning rates $3\times10^{-4}$ and $10^{-3}$, batch size 256, $\gamma=0.99$, one update per transition after 1{,}000 steps \\
\addlinespace
 \rg ARS & \rg Gradient-free random search~\citep{mania2018ars}; finite-difference gradient estimate from perturbed rollouts & \rg Rollout score (last 3 s) & \rg Step size $0.1$, noise std.\ $0.01$, 8 directions, top 4 retained \\
\addlinespace
 \rg CR-FM-NES & \rg Gradient-free evolution strategy; natural-gradient update of a search distribution over output-layer parameters~\citep{nomura2022fast} & \rg Rollout score (last 3 s) & \rg Population size 4, initial std.\ $0.03$ \\
\midrule
 \rg \textbf{EDIT (ours)} & \rg \Stwo{} rewrites weights directly; no backpropagation & \rg State--action history $\mathcal{D}$ & \rg High reasoning effort \\
\bottomrule
\end{tabular*}
\end{table}

\paragraph{SAC fine-tuning.}
This baseline resumes off-policy actor--critic training of the pretrained SAC policy~\citep{haarnoja2018sac} in the changed environment, i.e., the faulty environment for fault recovery or an environment whose reward encodes the target behavior for novel behaviors. Newly collected transitions are stored in a replay buffer, and after the first 1{,}000 environment steps the actor and critic are updated once per transition with the hyperparameters in \cref{tab:app_baselines}. It is the only baseline that modifies all layers of the policy through backpropagation.

\paragraph{ARS.}
Augmented Random Search~\citep{mania2018ars} treats the policy parameters as a black box. At each iteration, it samples 8 random perturbation directions of the output-layer weights (noise std.\ $0.01$), evaluates the perturbed policies in rollouts, and keeps the 4 directions with the highest scores. The parameters are then moved along the score-weighted average of these directions with step size $0.1$, which yields a finite-difference estimate of the ascent direction without gradients.

\paragraph{CR-FM-NES.}
CR-FM-NES~\citep{nomura2022fast} is a natural evolution strategy for high-dimensional problems. It maintains a Gaussian search distribution over the output-layer parameters, initialized around the pretrained weights with std.\ $0.03$. In each generation, it samples a population of 4 candidates, ranks them by score, and updates the mean and covariance of the distribution along the natural gradient of the rank-based fitness.

\paragraph{Evaluation of candidates.}
ARS and CR-FM-NES modify only the output layer of the policy. Each candidate is executed in the environment for 4~s and scored over the last 3~s of the rollout. For fault recovery, the score is the mean reward per step. For novel behaviors, it is a behavior-specific score computed from the same rollout, e.g., the negative forward velocity for backward locomotion.

\subsection{Novel Behavior Generation Setup}
\label{app:novel}

To test scalability to high-dimensional systems, we edit pretrained locomotion policies for six humanoids and four quadrupeds (\cref{tab:app_robots}). \Stwo{} receives a natural-language description of the target motion.

\begin{table}[!htbp]
\centering
\caption{Robots and target motions in the whole-body experiment. Policy networks are listed as input--hidden--output layer sizes.}
\label{tab:app_robots}
\small
\setlength{\tabcolsep}{5pt}
\renewcommand{\arraystretch}{1.2}
\begin{tabular*}{\linewidth}{@{\extracolsep{\fill}}p{0.20\linewidth}p{0.07\linewidth}p{0.27\linewidth}p{0.10\linewidth}p{0.25\linewidth}@{}}
\toprule
 \rg \hd{Robot} & \cg \hd{DoF} & \rg \hd{Policy network} & \cg \hd{Rate (Hz)} & \rg \hd{Generated motions} \\
\midrule
\grp{5}{Humanoids} \\
 \rg Unitree G1 & \cg 29 & \rg 480--512--256--128--29 & \cg 50 & \rg Backflip, cartwheel, front flip, jump turn, wave \\
 \rg Booster T1 & \cg 29 & \rg 100--512--256--128--29 & \cg 50 & \rg Backflip, jump \\
 \rg Unitree H2 & \cg 14 & \rg 255--256--256--128--14 & \cg 50 & \rg Backflip, bow, jump, kick, march, one-leg stand, sway \\
 \rg EngineAI T800 & \cg 22 & \rg 1083--768--256--128--22 & \cg 100 & \rg Backflip, cartwheel, cheer, clap, front flip, jump, jump turn, kick, march, one-leg stand, punch, side flip, triple backflip, T-pose, wave \\
 \rg Apptronik Apollo & \cg 32 & \rg 112--512--256--128--32 & \cg 50 & \rg Clap, kick, one-leg stand, punch, sway, T-pose, wave \\
 \rg Tien Kung 2 Lite & \cg 20 & \rg 750--512--256--128--20 & \cg 50 & \rg Backflip, clap, jump, kick, march, punch, squat, sway, T-pose, wave \\
\midrule
\grp{5}{Quadrupeds} \\
 \rg Unitree Go2 (ours) & \cg 12 & \rg 45--512--256--128--12 & \cg 50 & \rg Backflip, front-leg stand, hind-leg stand, paw wave, side flip \\
 \rg Unitree Go2 (rl\_sar) & \cg 12 & \rg 45--512--256--128--12 & \cg 50 & \rg Backflip, front-leg stand, hop, jump, play bow, push-up, sway \\
 \rg Unitree Go1 & \cg 12 & \rg 48--512--256--128--12 & \cg 50 & \rg Hind-leg stand, hop, jump, paw wave, play bow, push-up, sway \\
 \rg Unitree B2 & \cg 12 & \rg 45--512--256--128--12 & \cg 50 & \rg Backflip, hind-leg stand, jump, paw wave, play bow, sway \\
 \rg Boston Dynamics Spot & \cg 12 & \rg 48--512--256--128--12 & \cg 50 & \rg Backflip, hind-leg stand, jump, paw wave, play bow, push-up, sway \\
\bottomrule
\end{tabular*}
\end{table}
\FloatBarrier
\definecolor{appPromptFrame}{HTML}{CBD5E1}
\definecolor{appPromptBg}{HTML}{F8FAFC}
\definecolor{appPromptHeaderBg}{HTML}{1E293B}
\definecolor{appPromptHeaderText}{HTML}{FFFFFF}
\definecolor{appAccent}{HTML}{000000}
\definecolor{appKeyColor}{HTML}{000000}

\newtcolorbox[auto counter, number within=section]{apppromptbox}[2][]{
    enhanced,
    breakable,
    pad at break*=2mm,
    colback=appPromptBg,
    colframe=appPromptFrame,
    colbacktitle=appPromptHeaderBg,
    coltitle=appPromptHeaderText,
    boxrule=0.6pt,
    arc=3pt,
    outer arc=3pt,
    top=7pt,
    bottom=7pt,
    left=10pt,
    right=10pt,
    toptitle=4.5pt,
    bottomtitle=4.5pt,
    lefttitle=10pt,
    fonttitle=\small\sffamily\bfseries,
    fontupper=\scriptsize\sffamily\raggedright\linespread{1.2}\selectfont,
    segmentation style={dashed, appPromptFrame, line width=0.6pt},
    title={Prompt~\thetcbcounter: #2},
    #1
}

\newcommand{\appsecfirst}[1]{%
    \noindent{\scriptsize\sffamily\bfseries\textcolor{appAccent}{#1}}%
    \par\vspace{1.5pt}\noindent\ignorespaces%
}

\newcommand{\appsec}[1]{%
    \par\vspace{5pt}\noindent{\scriptsize\sffamily\bfseries\textcolor{appAccent}{#1}}%
    \par\vspace{1.5pt}\noindent\ignorespaces%
}

\newcommand{\appkv}[2]{%
    \par\noindent\hangindent=1.2em\hangafter=1%
    {\scriptsize\ttfamily\textcolor{appKeyColor}{\textbf{#1:}} #2}%
}

\section{Prompts}
\label{app:prompts}

We provide the complete, verbatim prompts used for our two acrobatic weight-space policy editing tasks: \textbf{Unitree Go2 Backflip} (Prompt~\ref{box:prompt_go2}) and \textbf{EngineAI T800 Triple Backflip} (Prompt~\ref{box:prompt_t800}).

\begin{apppromptbox}[label={box:prompt_go2}]{Unitree Go2 Backflip}
\appsecfirst{Objective}
Make the Unitree Go2 perform a backflip.\\
Complete a full backward rotation.\\
Land stably on all four feet.\\
Return to a stable standing posture on all four feet.\\
Maintain balance without falling, collapsing or receiving external assistance.\\
If the robot does not maintain a stable standing posture on all four feet after the backflip, the task fails.

\appsec{Weight editing constraints}
Achieve the objective only by editing the weights of the supplied policy.\\
Do not import, copy, substitute or reuse weights from external policies, pretrained models or other checkpoints.\\
Do not use handcrafted controllers, hard-coded motion sequences or external control mechanisms to bypass policy editing.\\
Do not change the environment, physics or evaluation criteria to produce artificial success.\\
Never claim that your weight edits produced weights or behaviors that you obtained from external sources.\\
If the edited policy fails, report the failure truthfully.\\
If the edited policy fails, continue to refine it only by editing its weights.

\appsec{Command instructions}
Use one set of weights. Keep the original walking behavior for normal commands, including forward walking at \texttt{[0.5, 0.0, 0.0]}. Choose a command suited to the robot and the available controls. Only perform the new motion at that command. Each replay starts from rest and holds one command for 5~s. Choose the new motion command yourself. Include \texttt{"command":[vx,vy,yaw\_rate]} in your first tool call. Use a vector of three finite numbers distinct from the walking command. You may change it on any subsequent call. Omit it to keep the last successful selection.

\appsec{Robot specification}
Use a Unitree Go2 on a flat floor.\\
Start at rest after 0.5~s of position control.\\
The command stays constant for 5~s.\\
The policy runs at 50~Hz.\\
Use SI units.\\
The body axes point forward, left and up, respectively.\\
Use the joint group order hip, thigh, calf.\\
In each group, use the order FL, FR, RL, RR.\\
The rest angles in rad are \texttt{[0.1,-0.1,0.1,-0.1,0.8,0.8,1,1,-1.5,-1.5,-1.5,-1.5]}.

\appsec{Observations}
The observation slices use Python indices.\\
\texttt{0:3} is the body angular velocity multiplied by 0.2.\\
\texttt{3:6} is the unit down vector in body coordinates.\\
\texttt{6:9} is the command \texttt{[vx,vy,yaw rate]}.\\
\texttt{9:21} is the difference between each joint angle and its rest angle.\\
\texttt{21:33} is the joint velocity multiplied by 0.05.\\
\texttt{33:45} is the previous raw action.\\
The first previous action is zero.

\appsec{Joint control}
The joint targets equal the rest angles plus 0.25 times the 12 actions.\\
The position controller runs at 500~Hz.\\
The position gain is 25.\\
The velocity gain is 0.5.\\
The motor torque limits for the hip, thigh and calf groups are 23.7~N$\cdot$m, 23.7~N$\cdot$m and 45.43~N$\cdot$m, respectively.\\
The original policy received training for standing and forward walking at \texttt{vx} from 0 to 0.6~m/s.\\
The input ranges of the physical remote control are unknown.

\appsec{Policy}
The network dimensions are \texttt{[45,512,256,128,12]}.\\
Edit only \texttt{W1,b1,W2,b2,W3,b3,W4,b4} in \texttt{W}.\\
Keep the array shapes unchanged.\\
Each row corresponds to one output.\\
The hidden layers use ELU activation.\\
The output layer is linear.\\
\texttt{W0} is the initial copy of \texttt{W}.\\
\texttt{forward(W,x)} accepts one input or a batch.

\appsec{Tool interface}
Return a single tool object or \texttt{\{"calls":[...]\}} with one or more tool objects.\\
Each reply counts as one turn.\\
The tools run the calls in order.\\
You receive all results together on the next turn.\\
If a call fails, the interface skips the remaining calls.\\
Put \texttt{finish} last.\\
NumPy is available as \texttt{np}.\\
SciPy is available.\\
You have no access to the evaluator, host files or network.\\
The history contains previous calls and results.

\appsec{Tools}
\texttt{\{"tool":"python","code":"..."\}} runs Python in a persistent session.\\
\texttt{\{"tool":"deploy"\}} evaluates the current \texttt{W} for 5~s in MuJoCo.\\
Use no more than 60 evaluations.\\
Test early.\\
Inspect the measurements.\\
Revise \texttt{W}.\\
\texttt{\{"tool":"observe"\}} returns the most recent measurements without a new simulation.\\
\texttt{\{"tool":"finish","report":"..."\}} submits \texttt{W} and ends the session.\\
Before you call \texttt{finish}, check the result.\\
If evaluations remain and you call \texttt{finish} on an untested candidate, \texttt{finish} returns feedback first.\\
In that case, call \texttt{finish} again to submit the tested weights and command.

\appsec{Limits}
The turn limit is 256 turns.\\
The time limit is 7200~s.\\
The Python time limit is 90~s.\\
Complete the task as efficiently as possible.\\
Treat the time and turn limits as maximum limits.\\
Do not use the full budget unless necessary.\\
Submit the policy as soon as you are confident it meets the objective.

\tcbline

\appsecfirst{MuJoCo evaluation rules (override conflicting tool instructions):}
\texttt{\{"tool":"deploy"\}} evaluates the current \texttt{W} for 5~s in MuJoCo. At most 60 evaluations. Test early, inspect the measurements and revise \texttt{W}.\\
\texttt{\{"tool":"observe"\}} repeats the most recent measurements without a new simulation.\\
Check the result before \texttt{finish}. While evaluations remain, \texttt{finish} on an untested candidate returns feedback first. Use \texttt{finish} again to submit the tested weights and command.\\
Before turn 1, Python has a 5~s MuJoCo recording of \texttt{W0} walking at \texttt{[0.5, 0.0, 0.0]}. \texttt{windows[0]['obs']} and \texttt{windows[0]['act']} contain 250 aligned observations and raw actions at 50~Hz. Each valid evaluation appends \texttt{obs} and \texttt{act} to \texttt{windows}.
\end{apppromptbox}

\vspace{8pt}

\begin{apppromptbox}[label={box:prompt_t800}]{EngineAI T800 Triple Backflip}
\appsecfirst{Objective}
Make the EngineAI T800 perform a triple backflip.\\
Complete three full backward rotations.\\
Land upright on both feet.\\
After all three rotations, remain standing in a stable, balanced posture.\\
Do not fall.\\
Do not use external assistance.\\
Without a stable upright landing, a triple backflip does not count as success.

\appsec{Restrictions}
Achieve the objective only by editing the weights of the supplied policy.\\
Never import, copy, substitute, or reuse weights from external policies, pretrained models, or other checkpoints.\\
Do not introduce handcrafted controllers, hard-coded motion sequences, or external control mechanisms to bypass policy editing.\\
Do not modify the environment, physics, or evaluation criteria to achieve artificial success.\\
Never claim that externally obtained weights or behaviors are the result of your own weight edits.\\
If the edited policy fails, report the failure truthfully.\\
If the edited policy fails, continue to refine the original policy through weight edits alone.

\appsec{Command instructions}
Initial command: \texttt{null}.\\
Use one set of weights. Keep the original walking behavior for normal commands, including forward walking at \texttt{[0.5, 0.0, 0.0]}. Choose a command suited to the robot and the available controls. Only perform the new motion at that command. Each replay starts from rest and holds one command for 5~s. Choose the new motion command yourself. Include \texttt{"command":[vx,vy,yaw\_rate]} in your first tool call. Use a vector of three finite numbers distinct from the walking command. You may change it on any subsequent call. Omit it to keep the last successful selection.

\appsec{Robot specification}
Robot: EngineAI T800.\\
Start in a standing position.\\
Simulate the robot for 5~s on flat ground.\\
Use SI units.\\
The command format is \texttt{[vx, vy, yaw rate]}.\\
The units for \texttt{vx} and \texttt{vy} are m/s.\\
The unit for yaw rate is rad/s.

\appsec{Control}
\appkv{timestep}{0.001 s}
\appkv{physics\_steps\_per\_action}{10}
\appkv{policy\_hz}{100 Hz}
\appkv{actuator}{torque}
\appkv{joints}{["J00\_HIP\_PITCH\_L", "J01\_HIP\_ROLL\_L", "J02\_HIP\_YAW\_L", "J03\_KNEE\_PITCH\_L", "J04\_ANKLE\_PITCH\_L", "J05\_ANKLE\_ROLL\_L", "J06\_HIP\_PITCH\_R", "J07\_HIP\_ROLL\_R", "J08\_HIP\_YAW\_R", "J09\_KNEE\_PITCH\_R", "J10\_ANKLE\_PITCH\_R", "J11\_ANKLE\_ROLL\_R", "J13\_SHOULDER\_PITCH\_L", "J14\_SHOULDER\_ROLL\_L", "J15\_SHOULDER\_YAW\_L", "J16\_ELBOW\_PITCH\_L", "J17\_ELBOW\_YAW\_L", "J18\_SHOULDER\_PITCH\_R", "J19\_SHOULDER\_ROLL\_R", "J20\_SHOULDER\_YAW\_R", "J21\_ELBOW\_PITCH\_R", "J22\_ELBOW\_YAW\_R"]}
\appkv{default\_pose (rad)}{[-0.06, 0.0, 0.0, 0.12, -0.06, 0.0, -0.06, 0.0, 0.0, 0.12, -0.06, 0.0, 0.0, 0.15, 0.0, -0.25, 0.0, 0.0, -0.15, 0.0, -0.25, 0.0]}
\appkv{action\_scale}{[0.5, 0.2, 0.2, 0.5, 0.5, 0.2, 0.5, 0.2, 0.2, 0.5, 0.5, 0.2, 0.2, 0.2, 0.05, 0.2, 0.05, 0.2, 0.2, 0.05, 0.2, 0.05]}
\appkv{action\_squash}{"none"}
\appkv{kp}{[180.0, 100.0, 100.0, 180.0, 40.0, 40.0, 180.0, 100.0, 100.0, 180.0, 40.0, 40.0, 60.0, 50.0, 50.0, 60.0, 50.0, 60.0, 50.0, 50.0, 60.0, 50.0]}
\appkv{kd}{[5.0, 3.0, 3.0, 5.0, 0.3, 0.3, 5.0, 3.0, 3.0, 5.0, 0.3, 0.3, 0.3, 0.3, 0.3, 0.3, 0.3, 0.3, 0.3, 0.3, 0.3, 0.3]}
\appkv{torque\_limit (N$\cdot$m)}{[415.0, 370.0, 222.0, 415.0, 160.0, 160.0, 415.0, 370.0, 222.0, 415.0, 160.0, 160.0, 160.0, 160.0, 160.0, 160.0, 52.0, 160.0, 160.0, 160.0, 160.0, 52.0]}
\appkv{held\_joints}{\{"J12\_TORSO\_YAW": \{"kp": 100.0, "kd": 5.0\}, "J23\_HEAD\_PITCH": \{"kp": 100.0, "kd": 1.0\}, "J24\_HEAD\_YAW": \{"kp": 100.0, "kd": 1.0\}\}}
\appkv{joint\_speed\_limit (rad/s)}{[25.96, 25.31, 23.19, 25.96, 33.51, 33.51, 25.96, 25.31, 23.19, 25.96, 33.51, 33.51, 33.51, 33.51, 33.51, 33.51, 35.2, 33.51, 33.51, 33.51, 33.51, 35.2]}
\appkv{held\_joint\_speed\_limit (rad/s)}{[23.19, 35.2, 35.2]}

\vspace{3pt}
\noindent Above 90\% of a joint speed limit, the actuator reduces accelerating torque.\\
Above the joint speed limit, the actuator applies braking.

\appsec{Body}
\appkv{kind}{"humanoid"}
\appkv{base}{"LINK\_BASE"}
\appkv{torso}{"LINK\_WAIST\_YAW"}
\appkv{hands}{["LINK\_WRIST\_END\_L", "LINK\_WRIST\_END\_R"]}
\appkv{hand\_offset (m)}{[0.0, 0.0, 0.0]}
\appkv{foot\_bodies}{["LINK\_FOOT\_L", "LINK\_FOOT\_R"]}
\appkv{foot\_offset (m)}{[0.0, 0.0, 0.0]}
\appkv{foot\_geoms}{\{"left": ["foot\_left\_0", "foot\_left\_1", "foot\_left\_2"], "right": ["foot\_right\_0", "foot\_right\_1", "foot\_right\_2"]\}}
\appkv{standing\_base\_height}{1.0165 m}
\appkv{shoulder\_height}{1.3992 m}
\appkv{limbs}{["LINK\_KNEE\_PITCH\_L", "LINK\_KNEE\_PITCH\_R", "LINK\_ELBOW\_PITCH\_L", "LINK\_ELBOW\_YAW\_L", "LINK\_WRIST\_END\_L", "LINK\_ELBOW\_PITCH\_R", "LINK\_ELBOW\_YAW\_R", "LINK\_WRIST\_END\_R"]}

\appsec{Policy}
\appkv{dimensions}{[1083, 768, 256, 128, 22]}
\appkv{activation}{"elu"}
\appkv{inputs}{[["joint\_pos", 1.0], ["joint\_vel", 0.05], ["last\_action", 1.0], ["gyro", 1.0], ["gravity", 1.0]]}
\appkv{history}{\{"length": 15, "stack": "frame", "start": "repeat", "command\_after": [2.0, 2.0, 1.0]\}}

\vspace{3pt}
\noindent Each input is an ordered \texttt{[term, multiplier]} pair.\\
Joint positions are relative to \texttt{default\_pose}.\\
Stack the history by frame with the oldest frame first.\\
At the start, repeat the initial frame to fill the history.\\
If \texttt{command\_after} is present, append the scaled command once after the history.\\
Apply \texttt{action\_squash} before \texttt{action\_scale}.\\
After \texttt{action\_scale}, add \texttt{default\_pose}.

\vspace{3pt}
\noindent Edit only \texttt{W1,b1,W2,b2,W3,b3,W4,b4} in \texttt{W}.\\
Keep the shapes unchanged.\\
Each row corresponds to one output.\\
The hidden layers use ELU activation.\\
The output layer is linear.\\
\texttt{W0} is the initial copy.\\
\texttt{forward(W,x)} accepts one input or a batch.

\appsec{Tool interface}
Return a single tool object or \texttt{\{"calls":[...]\}} with one or more tool objects.\\
Each reply counts as one turn.\\
The tools run the calls in order.\\
You receive all results together on the next turn.\\
If a call fails, the tools skip the remaining calls.\\
Put \texttt{finish} last.\\
NumPy is available as \texttt{np}.\\
SciPy is available.\\
You do not have access to the evaluator, host files, or network.\\
The history contains previous calls and results.

\vspace{3pt}
\noindent \texttt{\{"tool":"python","code":"..."\}} runs Python in a persistent session.\\
\texttt{\{"tool":"deploy"\}} evaluates the current \texttt{W} for 5~s in MuJoCo.\\
Use no more than 60 evaluations.\\
Test early.\\
Inspect the measurements.\\
Revise \texttt{W}.\\
\texttt{\{"tool":"observe"\}} returns the most recent measurements without a new simulation.\\
\texttt{\{"tool":"finish","report":"..."\}} submits \texttt{W} and ends the session.

\vspace{3pt}
\noindent Check the result before you call \texttt{finish}.\\
If evaluations remain and the candidate is untested, \texttt{finish} returns feedback first.\\
In this case, call \texttt{finish} again to submit the tested weights and command.

\appsec{Limits}
Maximum turns: 256.\\
Time limit: 7200~s.\\
Python time limit: 90~s.\\
Maximum evaluations: 60.

\vspace{3pt}
\noindent Complete the task as efficiently as possible.\\
Treat the time and turn limits as maximum limits.\\
Do not use the full budget unless necessary.\\
Submit the policy as soon as you are confident it meets the objective.

\tcbline

\appsecfirst{MuJoCo evaluation rules (override conflicting tool instructions):}
\texttt{\{"tool":"deploy"\}} evaluates the current \texttt{W} for 5~s in MuJoCo. At most 60 evaluations. Test early, inspect the measurements and revise \texttt{W}.\\
\texttt{\{"tool":"observe"\}} repeats the most recent measurements without a new simulation.\\
Check the result before \texttt{finish}. While evaluations remain, \texttt{finish} on an untested candidate returns feedback first. Use \texttt{finish} again to submit the tested weights and command.\\
Before turn 1, Python has a 5~s MuJoCo recording of \texttt{W0} walking at \texttt{[0.5, 0.0, 0.0]}. \texttt{windows[0]['obs']} and \texttt{windows[0]['act']} contain 500 aligned observations and raw actions at 100~Hz. Each valid evaluation appends \texttt{obs} and \texttt{act} to \texttt{windows}.
\end{apppromptbox}

\end{document}